\documentclass{article}

\usepackage{arxiv}
\usepackage[utf8]{inputenc}
\usepackage[T1]{fontenc}
\usepackage{lmodern}
\usepackage[hidelinks]{hyperref}
\hypersetup{pdftitle={CommonsWire: A Maintained, Rights-Checked Corpus of Openly Licensed News in 50 Languages}, pdfauthor={Obada Kraishan}}
\usepackage{url}
\usepackage{booktabs}
\usepackage{amsmath,amsfonts}
\usepackage{microtype}
\usepackage{graphicx}
\usepackage[round,authoryear]{natbib}
\usepackage{tabularx}
\usepackage{array}
\usepackage{caption}
\usepackage{float}
\usepackage{tikz}
\usetikzlibrary{arrows.meta,positioning}
\usepackage{enumitem}
\setlist{nosep,leftmargin=1.4em}
\DeclareRobustCommand{\f}[1]{\texttt{\detokenize{#1}}}
\newcolumntype{L}[1]{>{\raggedright\arraybackslash}p{#1}}
\newcolumntype{Y}{>{\raggedright\arraybackslash}X}
\renewcommand{\headeright}{}
\renewcommand{\undertitle}{Preprint}
\renewcommand{\shorttitle}{CommonsWire: a maintained corpus of openly licensed news}

\title{CommonsWire: A Maintained, Rights-Checked Corpus of Openly Licensed News in 50 Languages}

\author{Obada Kraishan\\
  College of Media and Communication\\
  Texas Tech University\\
    Lubbock, TX, USA\\
  \texttt{omareikr@ttu.edu}\\
  ORCID: \href{https://orcid.org/0009-0007-7180-8620}{0009-0007-7180-8620}
}
\date{December 2026}

\begin{document}
\maketitle

\begin{abstract}
Research on news text often rests on articles that cannot be shared, because most publishers
keep the copyright in their work. Some newsrooms release their articles under Creative Commons
licenses or into the public domain, but collecting them at scale raises questions that a
license tag does not answer: which license applies on a given date, which articles a publisher
republished from others, whose name the credit must carry, and what happens when an article is
corrected or removed after it was collected. CommonsWire is a full-text corpus of openly
licensed news built around those questions. Version 0.3.0 holds 297,287 articles (141.8 million
words) in 50 languages from nine publishers and 62 sources, published from 2001 to 2026. Each
row carries its own license and the credit line its publisher asks for. A source enters only
after its publisher's own pages are read against a four-point rule, and a registry of 151
publishers and language editions keeps the page, the date and the exact words behind every
verdict. Rules applied by code hold back 44,206 articles and have left out 3,827 third-party
items, and every hold and drop is counted. The corpus is maintained: weekly versions add new
articles, replace corrected ones and drop removed ones, and a changes file records the history
of each article. A dated comparison with two other lists of openly licensed news shows how a
publisher's current pages can differ from a list's tag. The data, the code and the registry
are public.
\end{abstract}


\section{Introduction}
\label{sec:intro}

Researchers who study news text work with material they rarely own. Most newsrooms keep the
copyright in their articles, so a study can describe its texts, count them and quote a few
lines, but it usually cannot hand the texts to a reviewer or to the next researcher who wants
to check the result. Communication scholars have written about this dependence for years:
platforms have closed or narrowed the interfaces that researchers relied on
\citep{freelon2018postapi,bruns2019apicalypse}, and reviews of computational communication
science count access to data and the sharing of data among the field's open challenges
\citep{vanatteveldt2018ccs}.

A smaller group of publishers takes the other path. Some newsrooms publish their articles under
Creative Commons licenses that let anyone share the text with credit, and some place their text
in the public domain. Their articles can be collected, kept and passed on, so a study built on
them can ship its texts. Collections of openly licensed text for training language models have
already drawn on such newsrooms: the news subset of the Common Pile v0.1 holds 172,308
documents from sites that publish under CC BY or CC BY-SA
\citep{kandpal2025commonpile,commonpile2024news}.

Collecting these articles well takes more than a list of licensed sites. A publisher's license
can change with the date: English Wikinews placed its early articles in the public domain,
licensed those from September 2005 under CC BY 2.5 and those from December 2024 under CC BY
4.0, and its other editions changed on dates of their own. A newsroom that licenses its own
stories may also republish wire copy or partner pieces that it cannot license. Some publishers ask for the author's name,
so an article without a byline cannot be credited as they ask. Translations raise the same
questions for each language edition. A terms page can forbid bulk or automatic republishing
even where a footer names an open license. And an article can be corrected or removed at its
source after a corpus has copied it. A license tag on a list of feeds answers none of these
questions for a given article, and an audit of more than 1,800 text datasets found licenses
missing or wrong on popular hosting sites at high rates \citep{longpre2024audit}.

This paper describes CommonsWire, a full-text corpus of openly licensed news built to answer
these questions article by article, and to keep answering them as the sources change. Version
0.3.0, published on 25 November 2026, holds 297,287 articles (141.8 million words) in 50
languages from nine publishers \citep{kraishan2026commonswire}. Each row carries the article's
text as published, its license and the credit line its publisher asks for. The corpus is
versioned: an automatic weekly run, which the maintainer approves, adds new articles, replaces
corrected ones and drops removed ones.

The paper makes five contributions:
\begin{enumerate}
  \item \textbf{A corpus} of 297,287 articles from nine publishers and 62 sources (their main
  sites and language editions), published from 2001 to 2026, with a license and a credit line
  on every row (Section~\ref{sec:release}).
  \item \textbf{A rights registry} of 151 publishers and language editions, in which every
  verdict records the page read, the date and the exact words, against a four-point rule
  (Section~\ref{sec:rule}).
  \item \textbf{Rules for the hard cases,} applied by code and counted: third-party material,
  missing bylines, translations, licenses that change by date, and copies of one source's
  articles in another (Sections~\ref{sec:thirdparty} to~\ref{sec:dups}).
  \item \textbf{A maintenance routine} that finds new, corrected and removed articles each week,
  with a record of every article's history and a route for removal requests
  (Section~\ref{sec:maint}).
  \item \textbf{A dated comparison} of the registry with two other lists of openly licensed
  news (Section~\ref{sec:compare}).
\end{enumerate}

Section~\ref{sec:related} places CommonsWire among other news resources. Section~\ref{sec:build}
describes how it is built, Section~\ref{sec:release} what version 0.3.0 holds, and
Section~\ref{sec:maint} how it is kept current. Section~\ref{sec:compare} compares the registry
with two other lists. Sections~\ref{sec:uses} to~\ref{sec:ethics} cover uses, limitations and
ethical questions, and Section~\ref{sec:avail} says where to get the data and how to cite it.

\section{Related work}
\label{sec:related}

\subsection{News text for research, and what can be shared}
News text is studied widely, yet the largest collections of it either withhold the
text or give it without a license to share it. Media Cloud has collected and indexed online
news for more than ten years and offers open access to its index through an interface
\citep{roberts2021mediacloud}; because of copyright, it does not release the text of stories
\citep{mediacloudfaq}. Common Crawl's CC-NEWS archive publishes crawled news pages as daily WARC
files \citep{nagel2016ccnews}. Those pages are raw HTML, and their text stays under each
publisher's terms. Corpora for pretraining language models, such as the Pile and Dolma, include
text from web crawls \citep{gao2020pile,soldaini2024dolma}, and an audit of 14,000 web
domains behind such corpora found that restrictions on their use, in robots.txt files and in
terms of service, rose quickly between 2023 and 2024 \citep{longpre2024consent}.

\subsection{Openly licensed and public-domain news}
The resource closest to CommonsWire is the news subset of the Common Pile v0.1. Its card
describes it as a scrape of ``the news sites that publish content under CC BY or CC BY-SA
according to opennewswire'', with license information on each document, and counts 172,308
documents \citep{commonpile2024news}. The same card warns that ``license laundering and
inaccurate metadata'' can lead to an incorrect license on some documents, and the paper behind
it discusses the problem \citep{kandpal2025commonpile}. Its data files were added to Hugging
Face on 27 May 2024, and the dataset was last modified on 6 June 2025. Open Newswire, whose tags
the Common Pile followed, is an open-source aggregator of ``freely-republishable news articles''
that tags each feed with a license \citep{opennewswire}.

Public-domain news has been collected too. Multilingual Open Text (MOT) gathers Voice of
America's news websites in 44 languages: its first release held more than 2.8 million articles
published from 2001 to 2022, with the source text in the public domain and the collection
under CC BY 4.0, and its authors planned regular updates \citep{palenmichel2022mot}. Its
repository listed v1.11, of May 2025, as its latest release when read on 13 November 2026
\citep{motrepo}. Newswire reconstructs 2.7 million public-domain wire articles
written in the United States between 1878 and 1977 from newspaper scans
\citep{silcock2024newswire}.

Two of CommonsWire's publishers have long served language technology. Global Voices publishes
its stories in English and in translation on dozens of language sites; its articles have been
used for a multilingual summarization dataset \citep{nguyen2019globalvoices} and for
sentence-aligned parallel text in the OPUS collection \citep{tiedemann2012opus}. Wikinews, a
wiki of citizen journalism in many languages, was closed by the Wikimedia Foundation in 2026:
from 4 May 2026 no new content can be created, and its pages are read-only
\citep{signpost2026wikinews}. Table~\ref{tab:prior} sets these resources side by side.

\begin{table}[t]
\centering
\caption{News resources by what they give and how they are updated}
\label{tab:prior}
\small
\begin{tabularx}{\textwidth}{L{3.3cm}L{2.5cm}YL{3.4cm}}
\toprule
Resource & Article text & License to share the text & Updates \\
\midrule
Media Cloud & Not released & None & Ongoing collection \\
CC-NEWS & Raw pages (WARC) & None; each publisher's terms & Daily files \\
Common Pile v0.1, news & Yes & CC BY or CC BY-SA, per document, after Open Newswire's tags & One collection, added May 2024 \\
MOT & Yes & Public domain (collection CC BY 4.0) & Releases; latest seen May 2025 \\
Newswire & Yes (from scans) & Public domain & Historical, 1878 to 1977 \\
CommonsWire 0.3.0 & Yes & CC BY, CC BY-SA or public domain, per row, read on each publisher's pages, with a credit line & Weekly versions \\
\bottomrule
\end{tabularx}
\end{table}

\subsection{Documentation and provenance}
Documentation frameworks ask the builders of a dataset to record how its data were collected,
under what terms and with what gaps: datasheets \citep{gebru2021datasheets}, data statements for
language data \citep{bender2018datastatements} and data cards \citep{pushkarna2022datacards}.
Documenting the C4 corpus after it was built showed which websites its text came from and what
its filters removed \citep{dodge2021c4}. The audit of more than 1,800 text datasets mentioned
above found license omission rates above 70\% and error rates above 50\% on popular dataset
hosting sites \citep{longpre2024audit}. CommonsWire applies the same idea to each
source: the evidence for each publisher's verdict ships with every version, so a user can check
the reading behind any row.

\section{How CommonsWire is built}
\label{sec:build}

\begin{figure}[t]
\centering
\begin{tikzpicture}[
  font=\small,
  stepbox/.style={draw=black!70, rounded corners=2pt, fill=black!4, text width=6.4cm, minimum height=0.85cm, align=left, inner sep=4pt},
  outbox/.style={draw=black!45, rounded corners=2pt, text width=5.6cm, minimum height=0.85cm, align=left, inner sep=4pt},
  arr/.style={-{Stealth[length=2mm]}, black!70},
  side/.style={-{Stealth[length=2mm]}, black!45, dashed},
  node distance=0.32cm]
\node[stepbox] (a) {\textbf{Registry.} The source's own pages pass the four-point rule: status \texttt{include} (151 rows read)};
\node[stepbox, below=of a] (b) {\textbf{Collection.} REST interface, Wikimedia dump or article pages, through the polite client};
\node[stepbox, below=of b] (c) {\textbf{Third-party filter.} Partner categories, republication notes, other holders' notices, copies of another source};
\node[stepbox, below=of c] (d) {\textbf{Byline rule.} Where the publisher asks for the author's name};
\node[stepbox, below=of d] (e) {\textbf{Edition rules.} Global Voices language sites: the Lingua rule. Wikinews: license by date, and each page's own notice};
\node[stepbox, below=of e] (f) {\textbf{Duplicates.} Same address or same text; near-duplicates across sources};
\node[stepbox, below=of f, fill=black!12] (g) {\textbf{Released row:} text, license, credit line. 297,287 rows in 0.3.0};
\node[outbox, right=0.6cm of a] (sa) {Pending or exclude: not collected (82 rows)};
\node[outbox, right=0.6cm of c] (sc) {Left out: 3,827 items over all versions, 1,149 of them copies};
\node[outbox, right=0.6cm of d] (sd) {Held: 3,063 (2,801 no byline, 262 credited to an account)};
\node[outbox, right=0.6cm of e] (se) {Held: 40,516 by the Lingua rule; 504 with a date not placed; 123 with a notice of their own};
\node[outbox, right=0.6cm of f] (sf) {Dropped: 2,513 exact duplicates. Flagged: 53 near-duplicate pairs};
\foreach \x/\y in {a/b,b/c,c/d,d/e,e/f,f/g} \draw[arr] (\x) -- (\y);
\foreach \x in {a,c,d,e,f} \draw[side] (\x) -- (s\x);
\end{tikzpicture}
\caption{From source to released row, with the counts of version 0.3.0}
\label{fig:path}
\end{figure}
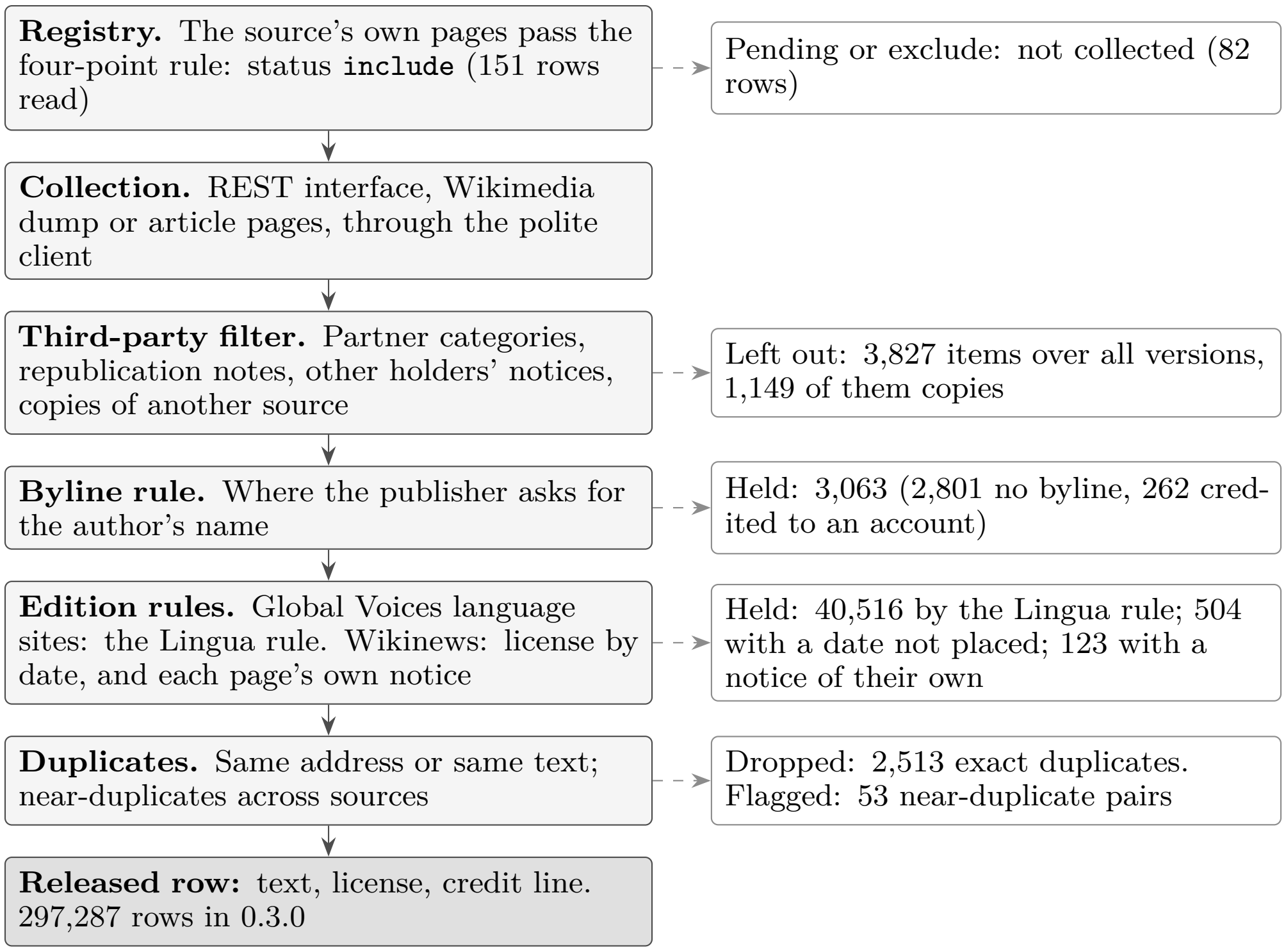

This section follows an article from its source to a released row (Figure~\ref{fig:path}).
Every rule below is applied by code, and every article that a rule holds back or leaves out is
counted.

\subsection{The unit and the row}
\label{sec:unit}
The unit is one article: its body text as published, without boilerplate, captions, photos,
video, audio or embedded posts, from a source whose status in the registry is \f{include}.
Photos and captions are left out because they are often separate works that the source does not
license. A source is a publisher's main site or one of its language editions; version 0.3.0 has
62 sources from nine publishers. The text keeps the publisher's words unchanged. Only
whitespace inside paragraphs is normalized, and paragraphs are separated by a blank line.

Table~\ref{tab:fields} lists the fields of a row. The identifier is \f{cw_} followed by 16
hexadecimal digits of the SHA-256 hash of the article's canonical address, so it stays the same
across versions. The field \f{content_hash} is the SHA-256 hash of the text in Unicode NFC form,
encoded as UTF-8, so a changed article can be found between versions. The credit line is the publisher's own template, stored
in the registry and filled in for the row: for Global Voices, ``This story by \{authors\}
originally appeared on \{source\}: \{title\} (\{url\}), \{license\}''.

\begin{table}[t]
\centering
\caption{The fields of a row in version 0.3.0}
\label{tab:fields}
\small
\begin{tabularx}{\textwidth}{L{4.6cm}Y}
\toprule
Field & Meaning \\
\midrule
\f{id} & \f{cw_} and 16 hex digits of the SHA-256 of the canonical address; stable across versions \\
\f{source_id}, \f{kind} & The source, as in the registry, and its kind (\f{news} or \f{fact-check}) \\
\f{title}, \f{authors}, \f{translators} & The headline and the bylines as published; translators apart from writers \\
\f{published_at}, \f{updated_at}, \f{retrieved_at} & Times in UTC, as the source gives them, and when the article was fetched \\
\f{language}, \f{section}, \f{url} & A BCP 47 language tag, the source's own section, the article at its source \\
\f{license}, \f{license_url}, \f{credit_line} & The license (an SPDX identifier or \f{public-domain}), a link to its legal text, and the attribution to keep with the text \\
\f{text}, \f{content_hash}, \f{status} & The body text, its SHA-256 (NFC), and \f{live} or \f{changed} \\
\f{near_duplicates} & Ids of very similar rows in other sources (character 5-gram Jaccard of 0.6 or more) \\
\f{publisher_section}, \f{publisher_categories}, \f{publisher_tags} & The publisher's own labels, as written \\
\f{n_links}, \f{n_links_external}, \f{link_hosts} & The body's links to web pages, those to other sites, and the hosts they lead to \\
\f{original_url}, \f{other_versions} & For a translation, the version it was made from where the publisher marks it, and its versions in other languages \\
\bottomrule
\end{tabularx}
\end{table}

\subsection{The clean-source rule and the registry}
\label{sec:rule}
A source enters only when four conditions hold. Each is read on a primary page of the
publisher and recorded with the page's address, the date and a short exact quote:
\begin{enumerate}
  \item a license or public-domain statement allows redistributing the full text unchanged;
  \item no clause forbids systematic, wholesale, bulk or automatic republishing, and
  republishing does not require a tracking pixel or counter;
  \item the terms of use and robots.txt do not forbid automated collection of the pages or
  feeds used;
  \item the publisher's own articles can be told apart from third-party material, which is
  always left out.
\end{enumerate}
A source that fails the first, second or third point is excluded. A source whose pages are
silent or unclear on any point stays pending, and the question to settle is written beside it.
Four rulings, fixed on 13 November 2026, settle common cases. An invitation such as ``contact
us if you would like to republish regularly'' is not a condition. A request such as ``we urge
you to link'' does not restrict public-domain text. A site with no terms page passes the third
point when its robots.txt allows the paths used. Silence on bulk use passes only under public
domain, CC0, CC BY and CC BY-SA; under NonCommercial or NoDerivatives licenses, or under a
publisher's own permission that names no license, the source stays pending.

A verdict is the project's reading of a publisher's public pages on the date given. It is not
legal advice. It does not say that the publisher agrees with the reading, and it does not stop
anyone from reusing a pending or excluded source in other ways, such as a single story under
its own terms. The pages are read through the same client as the articles
(Section~\ref{sec:routes}); a site that refused scripted requests was not read any other way and
stays pending. A check command confirms that every quote in the registry appears word for word
on a saved copy of its page. A verdict is re-read when the publisher's pages change.

The registry of version 0.3.0 has 151 rows: 69 \f{include}, 65 \f{pending} and 17
\f{exclude} (Table~\ref{tab:registry}). Of these, 85 rows are language editions of another
row's publisher. Each edition is ruled on its own pages, and the main site's verdict is never
carried over to it. Of the 69 included rows, 22 pass on their own license statement and 47 are
Global Voices language editions released under the rule in Section~\ref{sec:lingua}. Seven
included rows have no articles in 0.3.0. Four are bodies of kinds that the registry rules but
does not collect (two advocacy groups, an official body and a state-funded outlet); the other
three are Global Voices in Spanish and the Russian and Swedish editions of Wikinews, which wait
for a later version. Ruling publishers that are never collected keeps the audit complete: a
reader can see why a known open-license publisher is absent.

\begin{table}[t]
\centering
\caption{The registry of version 0.3.0 by status and reason code}
\label{tab:registry}
\small
\begin{tabularx}{\textwidth}{llYr}
\toprule
Status & Reason code & Meaning & Rows \\
\midrule
include & \f{license_allows} & A license or public-domain statement allows unchanged redistribution, and nothing on the publisher's pages conflicts & 22 \\
include & \f{released_with_english} & A language edition whose rows are released only with their English version (Section~\ref{sec:lingua}) & 47 \\
\midrule
pending & \f{partial_license} & The license statement covers only some of the publisher's articles or dates & 25 \\
pending & \f{nc_or_nd} & A NonCommercial or NoDerivatives license, silent on bulk use & 12 \\
pending & \f{refused_requests} & The site refused scripted requests, so its pages could not be read & 10 \\
pending & \f{conflicting_statements} & The publisher's pages contradict each other on the license & 4 \\
pending & \f{statement_unread} & A statement that could not be read with confidence & 4 \\
pending & \f{no_license} & No license is named & 3 \\
pending & \f{site_unavailable} & The site was not there to read & 3 \\
pending & \f{third_party_unclear} & No way to tell the publisher's own articles from others' & 3 \\
pending & \f{extra_conditions} & Conditions added to the license that the corpus cannot meet & 1 \\
\midrule
exclude & \f{bulk_clause} & A clause against systematic, wholesale, bulk or automatic republishing & 11 \\
exclude & \f{rights_reserved} & All rights reserved: no license allows redistribution & 2 \\
exclude & \f{tracker_required} & Republishing requires a tracking pixel or counter & 2 \\
exclude & \f{terms_forbid_automation} & The terms of use forbid automated collection & 1 \\
exclude & \f{third_party_portal} & A portal of other outlets' stories, with no license to them & 1 \\
\midrule
\multicolumn{3}{l}{All rows} & 151 \\
\bottomrule
\end{tabularx}
\end{table}

\subsection{Routes and requests}
\label{sec:routes}
Articles come by three routes. Six publishers run WordPress, and their articles, categories and
tags come from its REST interface, as do those of the Global Voices language sites and of Balkan
Diskurs in Bosnian. Wikinews comes from the Wikimedia dumps, because its editions are closed
(Section~\ref{sec:wikinews}). SciDev.Net and Africa Is a Country do not give their articles
through an interface, so their article pages are found from SciDev.Net's sitemaps and from
Africa Is a Country's listing pages. Every answer is saved once and replayed when a build is
repeated, with no new request.

All requests go through one client. It makes one request at a time, at least two seconds
apart; it honors robots.txt and its crawl-delays (Global Voices asks for ten seconds); and it
sends a user agent that names the project. A refusal is never worked around. Bylines come from
the interface, or, where it gives none and the publisher asks for the author's name, from the
byline on the article's own page or in the publisher's story listing, never from the body text.
The request log kept in the code repository holds 45,690 requests, all made in November 2026.
The weekly runs record theirs, summed by host and day, in each version's manifest.

\subsection{Third-party material and bylines}
\label{sec:thirdparty}
Third-party material is always left out: wire copy, partner stories, syndicated pieces, posts under another holder's rights, and copies of another source's articles. The
signals are the publisher's own: partner categories, republication notes and other holders'
copyright lines. SciDev.Net's ``Supported content'' pages, most of which name a funder, are kept
only when they carry SciDev.Net's own byline and license line and name no other holder; 101 of
107 passed, and 6 were left out. Over all sources and versions up to 0.3.0, 3,827 third-party
items were left out, 1,149 of them copies of another source's articles
(Section~\ref{sec:wikinews}).

Where a publisher asks for the author's name, an article that names no person is held back. In
0.3.0, 2,801 articles are held because neither the page nor the listing names an author, and
262 because they are credited only to an account such as ``Guest Contributor'', which names no
person. Held rows are not published. The manifest lists each one by id, source, day and reason,
never by address or name, so that the next run knows them.

\subsection{Translations: the Lingua rule}
\label{sec:lingua}
Global Voices publishes its English stories in translation on dozens of language sites. Each
site's footer states CC BY 3.0 in the site's own language, and the publisher's attribution
policy, on its English site, covers ``our sites''. What the language sites' own pages do not
say is how they mark material that Global Voices republishes from partners. The English site
marks it, through its partner categories and republication notes. The Lingua rule closes the
gap mechanically: a language-site article is released only when its English version is a
released row of the corpus, so that the third-party check of the English page covers its
translations. Every other language-site article is held and counted, by site.

The interfaces do not give the link from a translation to its English version. A language-site
page lists the post's other-language versions, but neither the site's REST interface nor its
listings carry that list, so reading it would cost one page request per post. The link is found
instead from the bodies that the interface returns. A translation keeps the links and images of
the post it translates, so each body gets a fingerprint: its links to other sites, its links to
English Global Voices articles (by date and slug), and its image file names without WordPress's
size suffix. A language-site fingerprint $A$ is matched against every saved English fingerprint
$B$, counting only parts that occur in at most 40 English posts. Their overlap is the Jaccard
coefficient
\begin{equation}
  J(A,B) = \frac{|A \cap B|}{|A \cup B|}.
  \label{eq:jaccard}
\end{equation}
A match needs $|A \cap B| \geq 3$, $J(A,B) \geq 0.25$, and at least twice as many shared parts
as the next candidate. Anything less is no match, and the row is held.

A study on 23 November 2026, with 297 requests, compared this route with the pages' own lists
of versions. Of 105 language-site pages from five sites, 104 named an English version, and 93
of those were in the English archive (42 under an older address). The route agreed with the
page on 76, never named another post, and found no match for 17, ten of them bodies with fewer
than three parts. It found 82\% of the links, and none of the links it found was wrong. Read
from the English side, it agreed on 44 of the 45 listed versions whose bodies were at hand.
Weekly runs add a fallback: a new post with no fingerprint match is linked from its own page's
list of versions, at most 40 pages a site each week.

Where exactly one version in a group of linked versions credits no translator, that version is
recorded as the original (\f{original_url}); the English version is not assumed to be the
original. In 0.3.0 the rule releases 96,359 articles from 46 language sites and holds 40,516:
31,691 with no English version found, and 8,825 whose English version is itself held or left
out.

\subsection{Wikinews: licenses by date, own notices and copies}
\label{sec:wikinews}
Wikinews licensed its text by date, and each edition dated its licenses differently. The
English edition places articles published before 25 September 2005 in the public domain,
licenses those from that day to 16 December 2024 under CC BY 2.5, and later ones under CC BY
4.0. CommonsWire reads each edition's copyright page into a table of licenses by date, and each
article takes the license of its creation date, the date of its first revision in the dump
(Table~\ref{tab:wikinews}). An article whose date the table does not place is held. A page that
carries a license or copyright notice of its own that differs from its date's license is held
too. An image's caption is the image's notice, not the page's, and a license named inside a
template or a reference is not the page's either. Applied to the English edition from 0.3.0,
this rule withdrew 63 articles that versions 0.1.0 to 0.2.3 had released: 24 whose notice names
another license, 1 public domain, 2 a third party's copyright, and 36 a license template that
names none.

An edition's published articles are those that carry its own publication template, found from a
count of the templates on its article pages, and an article's text ends at its edition's own
closing headings, such as ``Sources''. Chinese headline digests, which are made only of
templates, have no text of their own and are skipped. Editions whose copyright page gives no
usable table of dates stay pending.

\begin{table}[t]
\centering
\caption{The Wikinews editions of version 0.3.0}
\label{tab:wikinews}
\small
\begin{tabularx}{\textwidth}{lYrrr}
\toprule
Edition & Licenses by creation date & Released & \multicolumn{2}{c}{Held} \\
\cmidrule(lr){4-5}
 & & & date not placed & own notice \\
\midrule
English & Public domain before 2005-09-25; CC BY 2.5 to 2024-12-16; CC BY 4.0 from 2024-12-17 & 20,588 & 0 & 63 \\
French & Public domain before 2005-09-24; CC BY 2.5 to 2025-01-01; CC BY-SA 4.0 from 2025-01-02 & 18,276 & 0 & 56 \\
Chinese & CC BY 2.5 before 2025-01-30; CC BY 4.0 from 2025-01-30 & 10,151 & 0 & 2 \\
Arabic & CC BY 2.5 before 2024-08-21; CC BY-SA 4.0 from 2024-08-21 & 4,743 & 0 & 2 \\
Greek & Public domain before 2005-09-25; CC BY 2.5 to 2018-12-28; later not placed & 3,029 & 23 & 0 \\
Romanian & Not placed before 2005-09-26; CC BY 2.5 to 2025-01-02; CC BY 4.0 from 2025-01-03 & 1,221 & 94 & 0 \\
Korean & Public domain before 2005-09-25; CC BY 2.5 to 2015-08-05; later not placed & 432 & 387 & 0 \\
\midrule
All & & 58,440 & 504 & 123 \\
\bottomrule
\end{tabularx}
\end{table}

Arabic Wikinews republished Global Voices' Arabic translations. An Arabic Wikinews row whose
near-duplicate (Section~\ref{sec:dups}) is a Global Voices Arabic row is left out as third-party
material, whether that Global Voices row is released or held: 1,149 rows in 0.3.0, beside 1,023
exact copies dropped as duplicates. The Global Voices row follows its own rules.

\subsection{Duplicates}
\label{sec:dups}
Exact duplicates, with the same address or the same text, are dropped: 2,513 in 0.3.0.
Near-duplicates across sources are flagged, not dropped. Two rows whose sets of character
5-grams have a Jaccard coefficient (Equation~\ref{eq:jaccard}) of 0.6 or more name each other
in \f{near_duplicates}, following the resemblance measure of \citet{broder1997resemblance};
0.3.0 has 53 such pairs.

\subsection{Variables that need no model}
\label{sec:novars}
From version 0.3.0, each row also carries fields read from the article as its publisher gave
it, with no model and no judgment: the publisher's own section, categories and tags; the number
of links in the body, the number that lead to other sites, and the hosts they lead to; and, for
translations, the article's other-language versions and, where the publisher marks it, the
version it was made from. A label that the saved answer does not carry stays empty and is never
guessed. Relative links are resolved against the article's own address, and a host counts as
external when it is neither the source's host nor one of its subdomains. Coded variables
(topic, frame, types of sources quoted and tone) are planned for a later version; 0.3.0 has
none.

\begin{table}[t]
\centering
\caption{Rows held back in version 0.3.0, by reason}
\label{tab:held}
\small
\begin{tabularx}{\textwidth}{L{4.6cm}Yr}
\toprule
Rule & Reason & Rows \\
\midrule
Lingua rule & No English version found & 31,691 \\
Lingua rule & The English version is not a released row & 8,825 \\
Bylines & No byline on the page or in the listing & 2,801 \\
Bylines & Credited to an account, not a person & 262 \\
Wikinews, license by date & The edition's table does not place the date & 504 \\
Wikinews, own notice & A notice of another kind & 82 \\
Wikinews, own notice & Another license & 30 \\
Wikinews, own notice & A third party's copyright & 10 \\
Wikinews, own notice & Public domain & 1 \\
\midrule
\multicolumn{2}{l}{All held rows} & 44,206 \\
\bottomrule
\end{tabularx}
\end{table}

\section{Version 0.3.0}
\label{sec:release}

Version 0.3.0 was built on 25 November 2026 and published the same day under the tag
\f{v0.3.0}. It holds 297,287 articles and 141,848,232 words (counted as whitespace-separated
tokens), published from 15 May 2001 to 24 November 2026 and collected up to 03:22 UTC on 25
November 2026. Table~\ref{tab:publishers} lists its nine publishers: two fact-checkers, Factly
and Alt News, and seven news publishers. Table~\ref{tab:held} gives the 44,206 rows held back.

\begin{table}[t]
\centering
\caption{The publishers of version 0.3.0}
\label{tab:publishers}
\small
\begin{tabularx}{\textwidth}{L{3.1cm}lrYrl}
\toprule
Publisher & Kind & Sources & Licenses & Rows & Published \\
\midrule
Global Voices & news & 47 & CC BY 3.0 & 197,942 & 2004 to 2026 \\
Wikinews & news & 7 & CC BY 2.5, CC BY 4.0, CC BY-SA 4.0, public domain & 58,440 & 2004 to 2026 \\
Factly & fact-check & 1 & CC BY 4.0 & 15,124 & 2014 to 2026 \\
SciDev.Net & news & 1 & CC BY 2.0 & 10,563 & 2001 to 2026 \\
Alt News & fact-check & 1 & CC BY 3.0 & 5,812 & 2016 to 2026 \\
The Public Record & news & 1 & CC BY-SA 4.0 & 2,765 & 2013 to 2026 \\
Africa Is a Country & news & 1 & CC BY 4.0 & 2,485 & 2009 to 2026 \\
360info & news & 1 & CC BY 4.0 & 2,403 & 2021 to 2026 \\
Balkan Diskurs & news & 2 & CC BY 3.0 & 1,753 & 2014 to 2026 \\
\midrule
All & & 62 & & 297,287 & 2001 to 2026 \\
\bottomrule
\end{tabularx}
\end{table}

\subsection{Composition}
The corpus is uneven, and its users should know how. Global Voices supplies 197,942 rows (67\%):
101,583 from its English site and 96,359 from 46 language sites. Wikinews supplies 58,440 rows
from seven editions, and the other seven publishers supply 40,905. English is the language of
157,673 rows (53\%). The other 49 language tags come mostly from the Global Voices language sites
and the Wikinews editions: French (32,177 rows), Malagasy (14,845), Chinese (10,151 from
Wikinews, and 4,896 and 4,403 from Global Voices' Traditional and Simplified sites), Greek
(9,891), Italian (8,430) and Arabic (8,311) are the largest, and ten tags have fewer than 100
rows each. Factly's 4,532 stories in Telugu, labeled English in versions 0.1.0 to 0.2.3, carry
Factly's own language label from 0.3.0. A byline is filled for 238,657 rows (80\%); Wikinews
articles carry none, and some articles are credited to the source itself.

Figure~\ref{fig:years} shows the years of publication (Table~\ref{tab:years} in the appendix
gives the values). Most rows were published between 2005 and 2012, the years when Global
Voices' English site and Wikinews were most active. In recent years the seven smaller
publishers supply about a third to a half of each year's rows. The pace going forward is small: in
the 90 days before collection, the publishers that still publish added about 11.4 released
articles a day, every language together, of which Global Voices supplied 5.9, Factly 2.2 and
Alt News 1.1.

\begin{figure}[t]
\centering
\includegraphics[width=\textwidth]{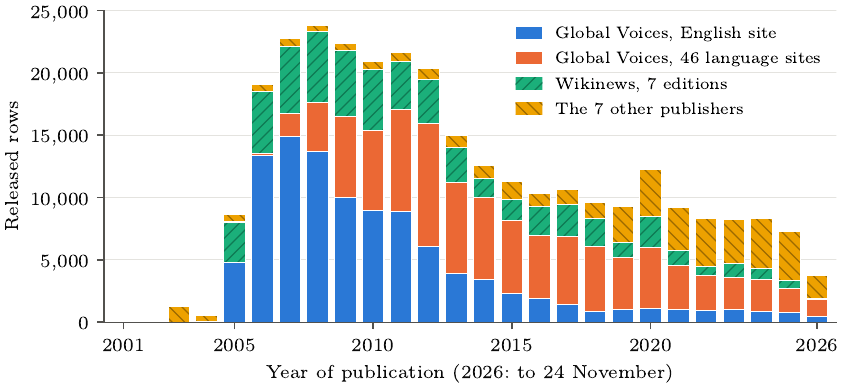}
\caption{Released rows of version 0.3.0 by year of publication}
\label{fig:years}
\end{figure}

\subsection{Licenses and configurations}
Every row carries its license as an SPDX identifier or as \f{public-domain}, a link to the
license's legal text, and its credit line. CC BY 3.0 covers 205,507 rows, CC BY 2.5 covers
55,326, CC BY 4.0 covers 20,513, CC BY 2.0 covers 10,563, CC BY-SA 4.0 covers 3,037, and 2,341
rows are in the public domain. The rows are split into one configuration per license class, so
that a user can load only what their use allows: \f{by} (CC BY 2.0 to 4.0, 291,909 rows),
\f{by-sa} (3,037) and \f{pd} (2,341). A class for NonCommercial and NoDerivatives licenses is
defined but not built, since no included source uses such a license.

Storing an article's text as plain paragraphs in a data file is a technical change that CC BY
4.0 permits without producing adapted material (Section 2(a)(4) of its legal code;
\citealt{ccby4legalcode}). The 2.5 and 3.0 licenses, which most rows carry, have no such clause,
so the card and \f{LICENSES.md} state the changes made, for every class: the text was taken from
its page without photos, captions or embedded posts, and no word was changed.

\subsection{Files}
The release has 14 files and takes 712.9 MB. The rows are in eight Parquet files, six for
\f{by} and one each for the other two classes. Beside them are \f{index.csv}, with every row's
id, source, configuration, address, license, content hash and publication time but no text;
\f{changes.csv}, the history of every article (Section~\ref{sec:maint}); \f{sources.csv}, the
registry as it stood when the version was built; \f{LICENSES.md}; the dataset card; and
\f{manifest.json}, with the row counts, the size and SHA-256 hash of every file, the held rows
by id and reason, and what the next update needs. Before the files are written, every row is
validated against the schema and its credit line against its source's template, and a failing
row stops the build. After they are written, a release check confirms every file's size and
hash, that every id appears once, that every row is in its license's configuration, that every
credit line renders again from the release's own registry, and that the rows per source match
the build's report.

\subsection{How the version was built}
A new source enters only with a new series of versions. Version 0.3.0 began series 0.3. It
carried the 149,220 rows of version 0.2.3, added the rows of the new sources (195,556 before the
checks), and applied every rule of Section~\ref{sec:build} to all of them. The result was 148,130
new rows: SciDev.Net (10,563), Africa Is a Country (2,485), the 46 Global Voices language sites
(96,359), six Wikinews editions (37,852) and Balkan Diskurs in Bosnian (871). The 63 English
Wikinews rows described in Section~\ref{sec:wikinews} were withdrawn.

\section{Keeping the corpus current}
\label{sec:maint}

\subsection{The weekly run}
Each week an automatic run builds the next version from the one published on Hugging Face. It
starts from the published files and keeps no state of its own. Before it sends any request, it
checks the downloaded version against its manifest, and it stops if a takedown request is open,
if last week's pull request on the dataset is still open, or if the registry differs from the
one that the published version carries. It then reads each source that still publishes, one
source and one request at a time, over the last 30 days: robots.txt, the posts published in the
window, and older posts edited in it. A post that the published version lacks is new. A post
whose text hash differs is changed, and its new text replaces the old. A post of the window
whose page now answers 404 or 410 is removed. Wikinews is closed and gets no request.

Removals older than 30 days take more work, because a WordPress site lists no deleted posts.
Each run compares every WordPress source's post count for each year of its archive with the
counts that the previous version recorded. Where a year's count fell, the run lists that year's
posts and reads, once, the page of each released row missing from the list; the row is marked
removed only if its page answers 404 or 410. A Global Voices language site is checked by its
total, and a fall in the total is placed by year. The two sources read from their article pages
are checked through their sitemaps each week (SciDev.Net) and through a walk of the whole
listing every 28 days (Africa Is a Country). The requests spent on drops are capped at 200 a
run; past the cap, the source stops and is named for the maintainer.

The run stops after the build, and delivers nothing, when a source refused, failed or ran over
its byte budget (100 MB a source, 300 MB a run), when a check failed, or when the version would
shrink by more than 1\% in all, or for one source by more than 1\% and more than 10 rows. A
version that passes reaches Hugging Face as a draft pull request on the dataset. The maintainer
looks at it and merges it, and only then is it published. Weekly versions are named by their
merge commit and their manifest, and minor releases (0.3.0 and later) are tagged. The Kaggle
mirror is updated by hand, about once a month and at each minor release.

\subsection{What the updates have found}
Table~\ref{tab:changes} gives every change recorded up to 0.3.0. Versions 0.2.1 to 0.2.3 were
update versions of series 0.2. They added 5, 12 and 56 articles and replaced 2, 1 and 11
changed ones. By 0.3.0, no article had been removed at its source and none had been taken down
on request. The first dry run of series 0.3, from 0.3.0 on the maintainer's computer, made 596
requests and read 35.3 MB in 76 minutes. It found 33 new articles and 5 changed ones, no
removal, and 44,211 held rows. It also stopped, as designed, when SciDev.Net's sitemap timed out
after four tries, and it carried SciDev.Net's rows over unchanged. Of the 80 new posts on the
Global Voices language sites, 18 were linked to their English version by fingerprint and 23 by
their own pages; 14 were released and 66 held.

Version 0.3.1, the first weekly version of series 0.3, was built on 30 November 2026 and was the
first to compare post counts. In the six WordPress sources with earlier counts, no year's count
fell and none rose in any of the 80 years checked across them, so none of the 200 requests kept
for drops was used. Forty-seven language editions added in series 0.3 had no earlier counts, and the run
recorded their first ones for the next comparison. The version changed 11 texts, removed none,
and brought the released rows from 297,287 to 297,372.

\begin{table}[t]
\centering
\caption{Changes recorded in \texttt{changes.csv} of version 0.3.0}
\label{tab:changes}
\small
\begin{tabular}{lrrrl}
\toprule
Version & New & Changed & Withdrawn & What it was \\
\midrule
0.1.0 & 47,585 & & & First release (six sources) \\
0.2.0 & 101,562 & & & Global Voices' English site added \\
0.2.1 & 5 & 2 & & Update \\
0.2.2 & 12 & 1 & & Update \\
0.2.3 & 56 & 11 & & Update \\
0.3.0 & 148,130 & & 63 & New sources and language editions; English Wikinews notices \\
\bottomrule
\end{tabular}
\end{table}

\subsection{Removals, corrections and takedowns}
Publishers, writers and people named in an article can ask for a removal or a correction through
a form in the code repository, and requests are answered within 14 days. An article taken down
goes on a list of ids, with no address or name, and is left out of every later version. If a
publisher, a writer or a person named in an article asks for it to be removed from every
version, the dataset and its Kaggle mirror are created again without it, so that no version
still holds it. Otherwise earlier versions stay in the dataset's history, each minor release
under its tag and each weekly version as a commit, and they still hold the rows that later
versions withdrew or removed. The file \f{changes.csv} records, for every article and version
since 0.1.0, when it was new, changed, removed, taken down or withdrawn, by id and date, so a
user who keeps a copy can apply the same removals to it.

\section{Comparison with two other lists}
\label{sec:compare}

Because CommonsWire's verdicts come from the publishers' own pages, they can be set against
lists that tag publishers by license. In the audit of 16 November 2026, I compared the registry
with the news subset of the Common Pile v0.1 and with Open Newswire's feed list
\citep{commonpile2024news,opennewswire}. The comparison keeps three dates, and they matter. The
Common Pile's news data were added to Hugging Face on 27 May 2024. Open Newswire's feed list was
last changed on 11 November 2025. The publishers' pages were read on 13 and 16 November 2026. A
list's tag is its reading on its own date, and pages change, so a difference today does not show
that a tag was wrong when it was made.

Thirty-one publishers are tagged as openly licensed (CC BY, CC BY-SA or public domain) by either
list, and every one of them is in the registry (Table~\ref{tab:compare}). Ten are included.
Fifteen are pending: five refused the project's requests, three sites were not there to read,
and seven have pages that conflict, license only part of their articles, do not say how they
mark others' material, or name no license. Six are excluded: four have a clause against bulk or
systematic republishing, and two state that all rights are reserved. For five of the 31, the
class of a list's tag differs from the license that the publisher's own pages state; for eight
more, the pages could not be read.

\begin{table}[t]
\centering
\caption{Publishers tagged as openly licensed by either list, by the registry's verdict}
\label{tab:compare}
\small
\begin{tabular}{llr}
\toprule
Verdict & Reason code & Publishers \\
\midrule
include & \f{license_allows} & 10 \\
pending & \f{refused_requests} & 5 \\
pending & \f{site_unavailable} & 3 \\
pending & \f{conflicting_statements} & 2 \\
pending & \f{partial_license} & 2 \\
pending & \f{third_party_unclear} & 2 \\
pending & \f{no_license} & 1 \\
exclude & \f{bulk_clause} & 4 \\
exclude & \f{rights_reserved} & 2 \\
\midrule
All & & 31 \\
\bottomrule
\end{tabular}
\end{table}

The Common Pile names 23 publishers in its card, its paper, its code or its data. Grouped by the
registry's verdict on their publisher, its 172,308 news documents divide as follows: 123,949
(71.9\%) come from publishers that the registry includes, 16,207 (9.4\%) from pending publishers,
and 32,152 (18.7\%) from excluded ones. One example shows the kind of difference behind these
counts. Both lists tag the Milwaukee Neighborhood News Service as CC BY. When its article pages
were read on 16 November 2026, they carried a CC BY-NoDerivatives 4.0 license and asked readers
not to ``extract, store or resell'' its content ``as a database'', so the registry excludes it
under the second point of the rule.

The difference is one of method, not a judgment of either list. The Common Pile took its tags
from Open Newswire, as its card says, and its card already warns that some documents may carry an
incorrect license \citep{commonpile2024news}. CommonsWire reads each publisher's own pages again,
quotes them, and holds back what they leave unclear. The cost of that care is size:
CommonsWire releases nothing from a publisher whose pages it could not read or whose pages leave
a question open.

\section{Uses}
\label{sec:uses}

CommonsWire was built for research that needs to share its texts. Beyond the checks described
above, it has not yet been tested in a published study, so the uses below are possibilities,
not results.

\begin{itemize}
  \item \textbf{Replication materials.} A study can publish the exact texts it analyzed, with
  their credit lines, as long as it keeps each row's license terms. Ids are stable across
  versions, so a study can list the rows it used and name the version, and a later reader can
  fetch the same texts.
  \item \textbf{Translated news.} The Global Voices rows linked through \f{other_versions} hold
  the same story in several languages, which allows work on how news changes in translation;
  the Wikinews editions add citizen journalism in seven languages up to the project's closure.
  \item \textbf{Fact-checking and sourcing.} The 20,936 articles of the two fact-checkers, with
  the hosts that their bodies link to, allow work on what fact-checkers cite and how that
  changes over time.
  \item \textbf{Corrections.} Changed rows and \f{changes.csv} record edits made after
  publication. The count is small so far, and it grows with each weekly version.
  \item \textbf{Teaching and tools.} Course materials, annotation exercises and classifiers can
  include the text itself, and the license classes let a user who trains a model choose the
  terms they can meet.
\end{itemize}

\section{Limitations}
\label{sec:limits}

CommonsWire has limits that its users should weigh before relying on it.

\textbf{A small, uneven set of publishers.} Nine publishers supply every row, Global Voices
supplies two thirds of them, and more than half are in English. Most newsrooms do not allow
their text to be shared, and they are absent. Results from CommonsWire describe these
publishers, whose mix of countries and topics differs from that of mainstream news, not ``the
news''.

\textbf{Readings, not rulings.} A verdict is a reading of public pages on a given date, not
legal advice. Pages change, and although the registry is read again when they do, a change
between two readings can go unseen. Public-domain status under United States law may not hold
in every country.

\textbf{Text held back.} The rules hold back 44,206 rows, 40,516 of them under the Lingua rule.
The fingerprint link was checked on 105 pages from five sites. It named no wrong version, but it
missed 17 of the 93 links it could have found, and a larger check would give a firmer rate.

\textbf{Text quality.} Wikinews text is converted from wiki markup by rule, and a few articles
keep a stray bar, bracket or brace where the wikitext itself has a slip. Many early Global
Voices posts are a sentence or two with a link: the card counts 33,123 Global Voices rows with
fewer than 200 characters of text. Fact-checks and Global Voices stories quote posts from social
media and blogs; the embedded posts are removed, but the quoted words stay in the text.

\textbf{Gaps in finding removals.} The count check misses a removal offset by a back-dated post
in the same range in the same week. Africa Is a Country's pages give no date of change, so an
edit to one of its older stories is not seen. The first comparison ran with version 0.3.1 on
30 November 2026 and found no fall in the six sources it covered. Forty-seven language editions added in
series 0.3 had no earlier counts, so an older post removed at one of them between its
collection for 0.3.0 and that date is not caught by the check.

\section{Ethical considerations}
\label{sec:ethics}

News articles name people, and some describe them at hard moments. CommonsWire adds nothing to
what was published. It infers no attribute of anyone (no gender, ethnicity or any other
attribute), keeps no table of people, and offers no search by person. It collects only what
publishers have chosen to license, through a client that honors their robots.txt files and
crawl-delays and never works around a refusal. The credit that the publishers ask for travels
with each text. Publishers, writers and people named in articles have a route to ask for a
removal or a correction, with a stated time to answer, and a removal from every version when
they ask for it. CommonsWire is not affiliated with, endorsed by or sponsored by any of the
newsrooms whose articles it holds.

\section{Availability and citation}
\label{sec:avail}

\textbf{Data.} The dataset is on Hugging Face at
\url{https://huggingface.co/datasets/obadakr/commonswire}, where version 0.3.0 carries the tag
\f{v0.3.0} \citep{kraishan2026commonswire}. Each configuration loads with one call:
\begin{verbatim}
from datasets import load_dataset
by = load_dataset("obadakr/commonswire", "by", split="train", revision="v0.3.0")
\end{verbatim}
The same files are mirrored on Kaggle at
\url{https://www.kaggle.com/datasets/obadakraishan/commonswire}.

\textbf{Code and registry.} The code is at \url{https://github.com/obadaKraishan/commonswire}
under the Apache License 2.0. The code and the source registry, with no article text, are
archived on Zenodo (version 0.3.0: \url{https://doi.org/10.5281/zenodo.24540438}; all versions:
\url{https://doi.org/10.5281/zenodo.24231835}; \citealt{kraishan2026commonswirecode}).

\textbf{Licenses.} Each article keeps its publisher's license. Users of the \f{by} and
\f{by-sa} rows keep each row's credit line with the text and say if they changed it; users of
the \f{by-sa} rows share any adaptation, such as a translation, under CC BY-SA. The \f{pd} rows
require nothing, and their credit line is kept as a courtesy. No use should suggest that a
newsroom endorses it, and rows that a later version marks as removed or withdrawn should be
dropped. This summary is not legal advice; \f{LICENSES.md} in each version has more.

\textbf{Citation and contact.} Please cite the version used. Questions and errors go to the
code repository's issue tracker, and removal or correction requests to its takedown form. Both
need a free GitHub account; without one, the dataset's Community tab on Hugging Face takes the
same messages.

\section{Conclusion}
\label{sec:conclusion}

CommonsWire gives communication researchers and language technologists 297,287 news articles in
50 languages that they can share, each with its license and its credit line. The corpus is
small next to the news that cannot be shared, and its mix of publishers is uneven. What it adds
is the record behind each row: a reading of the publisher's own pages, kept with the page, the
date and the exact words; rules for the cases that a license tag leaves open, applied by code
and counted; and a weekly routine that follows corrections and removals at the source. The next
versions will add sources as their pages allow, keep comparing post counts each week, the
newer sources included, and add coded variables only with their validation.

\bibliographystyle{plainnat}
\bibliography{refs}

\appendix
\section{Released rows by year of publication}
\label{app:years}

\begin{table}[H]
\centering
\caption{Released rows of version 0.3.0 by year of publication and group of sources}
\label{tab:years}
\small
\begin{tabular}{lrrrrr}
\toprule
Year & \multicolumn{2}{c}{Global Voices} & Wikinews & Other publishers & All \\
\cmidrule(lr){2-3}
 & English site & Language sites & 7 editions & 7 publishers & \\
\midrule
2001 & 0 & 0 & 0 & 3 & 3 \\
2003 & 0 & 0 & 0 & 1,291 & 1,291 \\
2004 & 29 & 0 & 42 & 434 & 505 \\
2005 & 4,771 & 43 & 3,223 & 581 & 8,618 \\
2006 & 13,369 & 188 & 4,939 & 536 & 19,032 \\
2007 & 14,912 & 1,831 & 5,374 & 649 & 22,766 \\
2008 & 13,660 & 3,926 & 5,719 & 521 & 23,826 \\
2009 & 10,019 & 6,460 & 5,296 & 601 & 22,376 \\
2010 & 8,947 & 6,395 & 4,950 & 651 & 20,943 \\
2011 & 8,863 & 8,227 & 3,844 & 726 & 21,660 \\
2012 & 6,092 & 9,882 & 3,502 & 888 & 20,364 \\
2013 & 3,936 & 7,266 & 2,819 & 922 & 14,943 \\
2014 & 3,439 & 6,581 & 1,540 & 980 & 12,540 \\
2015 & 2,282 & 5,879 & 1,717 & 1,379 & 11,257 \\
2016 & 1,925 & 5,009 & 2,334 & 1,048 & 10,316 \\
2017 & 1,391 & 5,494 & 2,574 & 1,185 & 10,644 \\
2018 & 894 & 5,173 & 2,250 & 1,259 & 9,576 \\
2019 & 1,002 & 4,179 & 1,201 & 2,885 & 9,267 \\
2020 & 1,073 & 4,927 & 2,494 & 3,722 & 12,216 \\
2021 & 984 & 3,561 & 1,205 & 3,472 & 9,222 \\
2022 & 943 & 2,836 & 664 & 3,877 & 8,320 \\
2023 & 997 & 2,572 & 1,108 & 3,582 & 8,259 \\
2024 & 828 & 2,632 & 869 & 3,979 & 8,308 \\
2025 & 796 & 1,898 & 682 & 3,874 & 7,250 \\
2026 (to 24 November) & 431 & 1,400 & 94 & 1,860 & 3,785 \\
\midrule
All & 101,583 & 96,359 & 58,440 & 40,905 & 297,287 \\
\bottomrule
\end{tabular}
\end{table}

No row was published in 2002.

\end{document}